\documentclass[lettersize,journal]{IEEEtran}
\usepackage{amsmath,amsfonts,amssymb}
\usepackage{algorithmic}
\usepackage{algorithm}
\usepackage{array}
\usepackage{booktabs}
\usepackage{bookmark}
\usepackage[caption=false,font=normalsize,labelfont=sf,textfont=sf]{subfig}
\usepackage{cite}
\usepackage{float}
\usepackage{graphicx}
\usepackage{hyperref}
\usepackage{listings}
\usepackage{multirow}
\usepackage{pifont}
\usepackage{stfloats}
\usepackage{svg}
\usepackage{textcomp}
\usepackage{url}
\usepackage{verbatim}
\usepackage{xcolor}
\usepackage{texlogos}

\definecolor{codegreen}{rgb}{0,0.6,0}
\definecolor{codeorange}{rgb}{1,0.3,0}
\definecolor{backcolour}{rgb}{0.95,0.95,0.92}

\newcommand{\cmark}{\ding{51}}%
\newcommand{\xmark}{\ding{55}}%

\lstdefinestyle{listingstyle}{
    backgroundcolor=\color{backcolour},   
    commentstyle=\color{codegreen},
    keywordstyle=\color{blue},
    stringstyle=\color{codeorange},
    basicstyle=\ttfamily\scriptsize,
    breakatwhitespace=false,         
    breaklines=true,                 
    captionpos=b,                    
    keepspaces=true,                 
    numbers=left,                    
    numbersep=5pt,                  
    showspaces=false,                
    showstringspaces=false,
    showtabs=false,                  
    tabsize=2,
}
\newfloat{program}{t}{lop}
\floatname{program}{Program}

\begin{document}

\title{Comparing approaches to deep learning in Fortran}

\author{
    J. G. Wallwork$^{1,*}$,
    \thanks{*Corresponding author, e-mail: jw2423[AT]cam.ac.uk.}
    \thanks{$\dagger$These authors contributed equally.}
    J. W. Atkinson$^{1,\dagger}$,
    \thanks{$^1$Institute of Computing for Climate Science, University of Cambridge, UK}
    M. Curcic$^{2,3,\dagger}$,
    \thanks{$^2$Department of Ocean Sciences, Rosenstiel School of Marine, Atmospheric, and Earth Science, University of Miami, Miami, Florida, USA}
    \thanks{$^3$Frost Institute for Data Science and Computing, University of Miami, Coral Gables, Florida, USA}
    T. Kurth$^{4,\dagger}$,
    \thanks{$^4$NVIDIA Corporation, Zurich, Switzerland}
    H. Reid$^{5,\dagger}$,
    \thanks{$^5$Met Office, Exeter, UK}
    J. Rodrigues$^{5,\dagger}$,
    J. Romero$^{6,\dagger}$,
    \thanks{$^6$NVIDIA Corporation, USA}
    
    D. Rouson$^{7,\dagger}$,
    \thanks{$^7$Lawrence Berkeley National Laboratory, California, USA}
    A. E. Shao$^{8,\dagger}$
    \thanks{$^8$AI Research Lab, Hewlett Packard Enterprise, Canada}
}

\maketitle

\begin{abstract}
Fortran is widely used for scientific computation in domains such as computational fluid dynamics, plasma physics, nuclear engineering, and weather and climate forecasting.
Due to the recent explosion in both the maturity and accessibility of deep learning techniques, scientific model developers increasingly seek to embed deep learning functionality within their models.
Until recently, this has been problematic for Fortran model developers because most deep learning libraries are written in Python, meaning that they must implement language inter-operation to expose this in their codes, implying a significant effort and a maintenance burden.
Several solutions to this problem have arisen in the past five years, each taking different approaches, ranging from cross-language interfaces for existing tools, to pure Fortran deep learning implementations.
In this paper, we conduct a comparison study between six such packages, highlighting relative strengths and weaknesses in different scenarios and demonstrating how to solve a simple problem in each framework.
The aim is for this paper to guide the reader towards the package that is best suited for their particular needs and use case.
\end{abstract}


\section{Introduction}
\IEEEPARstart{F}{ortran} remains the go-to language for scientific computing.
This is thanks to its built-in support for mathematical operations on multi-dimensional arrays, low-level efficiency, and broad compiler support, as well as considerable societal inertia.
Fortran has supported and continues to support critical infrastructure and cutting-edge research developments in a range of fields over the past seven decades, longer than any other high-level programming language.
Moreover, many modelling centres maintain and regularly use millions of lines of Fortran code, bringing with them years or decades of trusted results and a wealth of Fortran expertise in their staff.
The significant effort required to port large Fortran codes to a different programming language means that this should only be undertaken with very good reason.

Machine learning (ML), deep learning (DL), and artificial intelligence (AI) now play key roles in scientific computation.
This paper focuses on DL, which is a subset of ML that uses artificial neural networks to learn from data.
DL was conceived to mimic the way human brains process and learn from information, meaning that such technology is better suited for tasks such as image processing, natural language processing, and speech recognition than traditional methods.
DL methods are now mature, widely available, and feasible to run at scale thanks to the availability of both large volumes of training data and large-scale computing systems - particularly those based on GPUs.
However, the majority of DL libraries, such as the popular PyTorch \cite{PyTorch}, TensorFlow \cite{TensorFlow}, and JAX \cite{JAX} libraries, are written in Python and until recently no mature libraries were written in Fortran.
As such, the developers and maintainers of Fortran software have been unable to straightforwardly make use of DL developments.
As of 2022, ``Fortran [had] not seen much application in the computationally intensive area of neural networks for machine learning despite being a performant parallel array-oriented language'', \cite[pp. 67]{kedward2022state}.

Broadly, there are three 
options for overcoming the issue posed above: (1) implement a DL framework in Fortran, (2) interface to existing tools from Fortran, or (3) port from Fortran to a DL framework.
Approach (3) can generally be disregarded for the reason already mentioned.
This paper compares six packages that fall into categories (1) and (2).

Interfacing comes with the advantage of being able to reuse existing code (thereby reducing development effort), although the implied dependence can be problematic if upstream packages make regular or significant API changes.
Writing a DL library from scratch, on the other hand, poses a considerable initial effort and means that continued additions are required to keep up to date with the latest DL developments.
However, working with a single programming language simplifies development and being in control of the entire DL workflow has clear benefits.
This study considers two packages that fall under approach (1) and four packages that fall under (2).

The two approach (1) packages we include are \emph{neural-fortran} \cite{neural-fortran} and \emph{Fiats} \cite{fiats}.
Compared with the other packages considered, neural-fortran is notable for having the longest development history, the most open-source contributors, and the highest adoption in research, notably to accelerate atmospheric radiative transfer parameterization \cite{ukkonen2020accelerating,ukkonen2022exploring} and combustion simulations \cite{chi2021fly,chi2022efficient}.
Both neural-fortran and Fiats focus on expanding the community tooling available in the Fortran ecosystem and implementing efficient, parallel training and inference on neural networks.

Approach (2) may be refined into subcategories, as described in \cite{Eophis} and enumerated below.
Some interfaces are based on a \cpluspluslogo\ backend for the DL package -- approach (2a).
We include two such interfaces for PyTorch:
\emph{FTorch} \cite{FTorch} and \emph{TorchFort} \cite{TorchFort}.
Both use the \texttt{iso\_c\_binding} C inter-operability module introduced in Fortran 2003, coupling to the \texttt{libtorch} \cpluspluslogo\ backend.

Alternatively, the interface may be viewed in a higher level of abstraction -- approach (2b).
\emph{ENNUF} \cite{ENNUF} is a Python-based package which reads in models created and trained using Python-based frameworks such as PyTorch and TensorFlow and auto-generates Fortran code to run inference with them.
\emph{SmartSim} \cite{SmartSim}, on the other hand, provides a more general language inter-operation solution, with support for components in Fortran, C, \cpluspluslogo, and Python.
SmartSim uses a database approach to transfer data between programming languages.

Three other packages not included in this study are nonetheless notable early solutions.
The \emph{Fortran-Keras Bridge (FKB)} \cite{FKB} provides an interface between Fortran and the Keras ML library, which gained significant interest but is no longer suitable because it was developed for a version of Keras that is no longer supported.
\emph{Forpy} \cite{Forpy} and \emph{call\_py\_fort} \cite{call_py_fort}, on the other hand, allow the user to access an active Python runtime from Fortran.
Here Forpy and call\_py\_fort are representative of an alternative approach (2c), in which Python code is called directly from Fortran.
To the best of the authors' knowledge, there are no well-used and maintained packages following such an approach today.

There also exist domain-specific packages.
The Fortran-oriented package \emph{ATHENA} \cite{ATHENA} implements a wide array of DL architectures in Fortran with a particular focus on physics applications.
The geoscience domain includes several packages, such as the pure Fortran \emph{PUMAS (Parameterization of Unified Microphysics Across Scales)} \cite{PUMAS}, PyTorch interface \emph{TorchClim} \cite{TorchClim}, and \emph{Eophis} \cite{Eophis}, which enables the deployment of Python scripts (e.g., for DL inference) within Fortran/C code via the OASIS coupler \cite{OASIS}, which is widely used in the geoscientific modelling community.
Yet another example is \cite{FV3GFS}, which provides Python bindings for the NOAA FB3GFS atmospheric model and uses this interface to interact with Python-based DL tools -- another approach, (2d).
Approach (2d) is intrinsically domain-specific and therefore is not considered further in this paper.


Additionaly, there are emerging solutions in a further approach (2e), not considered in \cite{Eophis}, involving compiler-level interfacing.
One is the \emph{Enzyme} automatic differentiation framework \cite{Enzyme}, which operates on LLVM or MLIR and exposes hooks in higher-level languages; Fortran bindings have been recently developed.
Working on this low level enables interaction with DL packages via LLVM interfaces or orchestrated by tools such as \emph{Tesseract} \cite{Tesseract} or the \emph{Enzyme-JAX} package \cite{Enzyme-JAX}.

To summarise the available approaches:
\begin{enumerate}
    \item[(1)]  Implement DL in Fortran
    \item[(2a)] Low-level interface to DL package
    \item[(2b)] High-level interface to DL package
    \item[(2c)] Run DL package directly from Fortran
    \item[(2d)] Couple via bindings for Fortran package
    \item[(2e)] Compiler-level interface with DL package
    \item[(3)]  Port from Fortran to language used by DL package
\end{enumerate}
For an up-to-date Fortran DL package list, see the \href{https://fortran-lang.org/} Fortran-lang community package index's {\tt deep-learning} tag~\cite{Fortran-lang}.
Given that the Fortran-lang webpage is the central place for information related to Fortran, it is in the interest of package authors to add their packages to the index.
The survey for this study may be replicated by reviewing the packages with the \texttt{deep-learning} tag and the associated metadata shown for each package, e.g., date of last commit.

In the remainder of this paper,
Section \ref{sec:packages} describes six prominent Fortran DL solutions, including key features, `unique selling points', and listings implementing a common DL example using each package.
Maintainers of those packages are included as coauthors to ensure accuracy of the information presented.
Section \ref{sec:comparison} qualitatively compares the packages' implementation approaches, their core functionality, high-performance computing (HPC) support, and interfaces to other frameworks.
We endeavour to provide recommendations for the reader based on their particular needs and use case in Section \ref{sec:recommendations}.
Section \ref{sec:conclusion} draws conclusions.


\section{Package descriptions}\label{sec:packages}

\begin{figure}[htp]
\centering
\includegraphics[width=\linewidth]{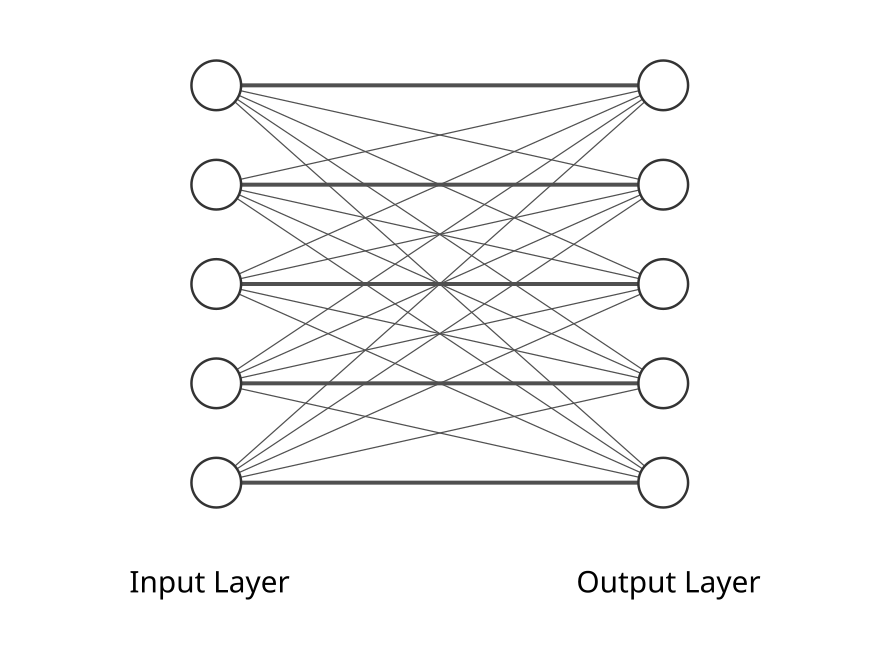}
\caption{
    Diagram representing the SimpleNet architecture, consisting of input and output layers, both with five nodes.
    The edges represented by bold, horizontal lines have weight 2, while other edges have weight 0.
}
\label{fig:hello:simplenet}
\end{figure}

The following six subsections describe each package, offering qualitative evaluations, case-study references, and highlights.
The SimpleNet example comprises a fully-connected neural network with only linear input and output layers.
The network functions to double each input-tensor entry.
Both the input and output tensors are expected to be rank-1 (i.e., vectors) with five entries.
Clearly, SimpleNet is not of practical use - it merely serves as a demonstration.
Figure \ref{fig:hello:simplenet} provides a schematic of the network.

Listing \ref{lst:hello:pytorch}  implementation SimpleNet in PyTorch.
Executing the listing as a Python script would write the model out in PyTorch format with file extension \texttt{.pt}.
This SimpleNet version serves as a reference and the starting point for the FTorch, TorchFort, ENNUF, and SmartSim implementations.
\begin{program}[t]
\begin{lstlisting}[language=Python, caption={Code snippet defining SimpleNet using PyTorch.}, label={lst:hello:pytorch}, numbers=none]
import torch


class SimpleNet(torch.nn.Module):
    """PyTorch module multiplying an input vector by 2."""

    def __init__(self) -> None:
        """Initialize the SimpleNet model."""
        super().__init__()
        self._fwd_seq = nn.Sequential(
            torch.nn.Linear(5, 5, bias=False),
        )
        with torch.inference_mode():
            self._fwd_seq[0].weight = (
                nn.Parameter(2.0 * torch.eye(5))
            )

    def forward(self, batch: torch.Tensor) -> torch.Tensor:
        """
        Pass ``batch`` through the model.

        :arg batch: a mini-batch of length-5 input vectors
        :type batch: torch.Tensor
        :return: batch scaled by 2
        :rtype: torch.Tensor
        """
        return self._fwd_seq(batch)


if __name__ == "__main__":
    model = SimpleNet()
    torch.save(model.state_dict(), "model_pytorch.pt")
\end{lstlisting}
\end{program}

\subsection{FTorch}\label{subsec:packages:ftorch}

FTorch \cite{FTorch} is a Fortran interface for the Torch (a.k.a. \texttt{libtorch}) \cpluspluslogo\ backend of PyTorch.
It provides Fortran \texttt{inferface} blocks for a subset of the \cpluspluslogo\ functions provided by Torch, making use of \texttt{iso\_c\_binding}.
The interface handles pointer conversion so that the Fortran and \cpluspluslogo\ code operate on the same data.
For example, when Fortran arrays are passed to FTorch through the \texttt{torch\_tensor\_from\_array} subroutine, the underlying Torch tensor objects contain pointers to these arrays.
This means that modifying one of the Fortran arrays is reflected in changes in its corresponding Torch tensor and vice versa.

Building on PyTorch's support for many GPU backends, FTorch allows offloading of tensors and models to CUDA, XPU, HIP, and MPS for NVIDIA, Intel, AMD, and Apple Silicon GPU devices, respectively.

While FTorch has mostly been used in the `offline training' setting, support has recently been added for online training, i.e., training in Fortran with FTorch rather than in Python with PyTorch.
This has been facilitated by exposing the automatic differentiation functionality from Torch's Autograd module.

FTorch has a thriving user community and has benefited from open hackathons, workshops, and participation in Hacktoberfest.
It has been used to provide DL functionality in several geoscientific modelling studies \cite{Mansfield2024,Heuer2024,Hu2025}.
FTorch has mainly been used in geoscience, but has recently found new users in nuclear physics and computational chemistry.

\subsubsection*{SimpleNet implementation}

Given the PyTorch model definition in Listing \ref{lst:hello:pytorch}, FTorch provides the utility Python script \texttt{pt2ts}, which can be used to convert the (pickled, not machine portable) PyTorch model file \texttt{model\_pytorch.pt} to use the portable TorchScript format.
This can be achieved by running the following code on the command line, which writes out the TorchScript model as \texttt{model\_torchscript.pt}.

\begin{small}
\begin{verbatim}
pt2ts SimpleNet \
  --model_definition_file model_pytorch.py \
  --input_model_file model_pytorch.pt \
  --output_model_file model_torchscript.pt
\end{verbatim}
\end{small}

Given this TorchScript model file, Listing \ref{lst:hello:ftorch} demonstrates how to load it and run inference on a CPU in Fortran.
Since the output array \texttt{out\_data} is associated with the output tensor via a pointer on lines 28-29, we can make use of the output values immediately after the inference call on lines 32-33.
\begin{program}[t]
\begin{lstlisting}[language=Fortran, caption={Fortran program for running inference on SimpleNet using FTorch.}, label={lst:hello:ftorch}, numbers=left]
program simplenet_ftorch
  use, intrinsic :: iso_fortran_env, only : sp => real32
  use ftorch, only: torch_kCPU, torch_tensor, &
                    torch_tensor_from_array, &
                    torch_model, torch_model_load, &
                    torch_model_forward
  implicit none

  ! Set working precision for reals
  integer, parameter :: wp = sp

  ! Set up Fortran data structures
  integer, parameter :: N = 5 ! layer size
  real(wp), dimension(N), target :: in_data
  real(wp), dimension(N), target :: out_data

  ! Set up Torch data structures
  type(torch_model) :: model
  type(torch_tensor), dimension(1) :: in_tensors
  type(torch_tensor), dimension(1) :: out_tensors

  ! Initialise arbitrary input data
  in_data = [0.0_wp, 1.0_wp, 2.0_wp, 3.0_wp, 4.0_wp]

  ! Create Torch input/output tensors from the above arrays
  call torch_tensor_from_array(in_tensors(1), in_data, &
                               torch_kCPU)
  call torch_tensor_from_array(out_tensors(1), out_data, &
                               torch_kCPU)

  ! Load TorchScript model
  call torch_model_load(model, "model_torchscript.pt", &
                               torch_kCPU)

  ! Run inference
  call torch_model_forward(model, in_tensors, out_tensors)
  write (*,*) "Model output:"
  write (*,*) out_data(:)
end program simplenet_ftorch
\end{lstlisting}
\end{program}

Modifying Listing \ref{lst:hello:ftorch} to run on a GPU device and provide output on the CPU amounts to replacing the \texttt{torch\_kCPU} on lines 27 and 33 with \texttt{torch\_kCUDA}, \texttt{torch\_kHIP}, \texttt{torch\_kXPU}, or \texttt{torch\_kMPS} for NVIDIA, AMD, Intel, or Apple Silicon GPUs, as appropriate.


\subsection{TorchFort}\label{subsec:packages:torchfort}

The design of TorchFort seeks to address use cases where practitioners with scientific Fortran programs would like to integrate DL training and inference directly in their existing code bases with minimal engineering overhead on the Fortran side. Examples for such overhead include the implementation of a full training loop including loss reporting and other relevant metrics and the manual implementation of save and restore mechanics.
Instead, TorchFort aims at providing a minimal yet configurable interface to enable rapid prototyping with just a few lines of code changes. At the same time, TorchFort provides the flexibility and performance benefits of one the most popular DL frameworks, PyTorch.

TorchFort implements high-level wrappers in Fortran and C to abstract most of the complexity and boilerplate relevant for implementing DL training and inference in \texttt{libtorch} directly. The interface is designed in a way to mimic the use patterns of conventional numerical libraries such as BLAS, LAPACK, or FFTW.
This way, TorchFort maintains ease of use and integration into existing Fortran programs while preserving the utility of \texttt{libtorch}; in particular, the flexibility in selecting and tweaking model architectures. In that regard, TorchFort models are fully interoperable with PyTorch and thus can be used and modified from PyTorch's conventional Python-based frontend.

The TorchFort Fortran API is comprised of a select set of subroutines that enable users to control model training and inference from Fortran. The API includes subroutines to initialize a model and training configuration (e.g., loss type, optimizer type, hyperparameters) from an input configuration file, run a training or inference step on the model using input and target data stored in Fortran arrays, and several other utility routines for saving/loading model checkpoints. The Fortran API is intentionally kept high-level, insulating users from PyTorch/\texttt{libtorch} specifics. For example, the training and inference APIs accept standard Fortran arrays in lieu of a Fortran-wrapped version of torch Tensor objects. The library internally handles data conversion from Fortran arrays to torch Tensors for model input and back to Fortran arrays for model output tensors. It also handles device placement transparently, e.g., TorchFort moves data between CPU and GPU if the input data and model weights reside on different devices.

The approach of abstracting complexity away from the user allows TorchFort to provide more advanced DL features such as reinforcement learning (RL). RL requires a tight feedback loop between the application it is driving and providing state data relevant to the decision making of the RL algorithm.
Furthermore, in the RL space there are a few standardized algorithms that can deal with a wide variety of real world problems.
However, correctly implementing and thoroughly testing RL algorithms is a major effort and this is why many practitioners rely on frameworks such as Stable Baselines \cite{stablebaselines2018} or Spinning Up \cite{spinningup2018} by OpenAI.
These two aspects, i.e. the requirement of tight integration with any application and the fact that the RL practitioner usually does not need to modify the algorithm beyond tuning certain calibration knobs, align well with TorchFort's design philosophy.

\subsubsection*{SimpleNet implementation}

TorchFort requires a YAML configuration file for each experiment.
A minimal configuration file for the SimpleNet example is shown in Listing \ref{lst:hello:torchfort_config}, which specifies the report frequency and the model file to load.
Like FTorch, TorchFort requires models saved in TorchScript format.
\begin{program}[t]
\begin{lstlisting}[caption={YAML configuration file for running inference on SimpleNet using TorchFort.}, label={lst:hello:torchfort_config}, numbers=none]
general:
  report_frequency: 1

model:
  type: torchscript
  parameters:
    filename: "model_torchscript.pt"
\end{lstlisting}
\end{program}

Given that the configuration in Listing \ref{lst:hello:torchfort_config} contained in a file \texttt{config\_simplenet.yml}, the Fortran program in Listing \ref{lst:hello:torchfort} can be used to run the example.
A model is created on the CPU device type, which is encoded by \texttt{TORCHFORT\_DEVICE\_CPU}.
The \texttt{"simplenet"} label is a unique identifier used to retrieve the model from the model registry.
Unlike FTorch, TorchFort does not require the user to create tensor objects - the association of Fortran arrays and Torch tensors is handled by the library.
Instead, Fortran arrays can be passed directly to the \texttt{torchfort\_inference} function and used for input and output.
\begin{program}[t]
\begin{lstlisting}[language=Fortran, caption={Fortran program for running inference on SimpleNet using TorchFort.}, label={lst:hello:torchfort}, numbers=none]
program simplenet_torchfort
  use, intrinsic :: iso_fortran_env, only : sp => real32
  use torchfort, only: torchfort_create_model, &
                       torchfort_inference, &
                       TORCHFORT_DEVICE_CPU, &
                       TORCHFORT_RESULT_SUCCESS
  implicit none

  ! Set working precision for reals
  integer, parameter :: wp = sp

  ! Set up Fortran data structures
  integer, parameter :: N = 5 ! layer size
  real(wp), dimension(N) :: in_data
  real(wp), dimension(N) :: out_data

  ! Path of TorchFort configuration file
  character(len=256) :: configfile = "config_simplenet.yml"

  ! Initialise arbitrary input data
  in_data = [0.0_wp, 1.0_wp, 2.0_wp, 3.0_wp, 4.0_wp]

  ! Create TorchFort model instance with label "simplenet"
  call check_torchfort(torchfort_create_model( &
    "simplenet", configfile, TORCHFORT_DEVICE_CPU &
  ))

  ! Run inference
  call check_torchfort(torchfort_inference( &
    "simplenet", in_data, out_data &
  ))
  write(*,*) "Model output:"
  write(*,*) out_data

contains

  ! Optional helper subroutine to check TorchFort return
  ! values and stop on errors.
  subroutine check_torchfort(istat)
    implicit none
    integer :: istat
    if (istat .ne. TORCHFORT_RESULT_SUCCESS)
      stop("TorchFort error detected.")
  end subroutine check_torchfort

end program simplenet_torchfort
\end{lstlisting}
\end{program}

The user can pass data residing on CPU (regular Fortran arrays) or GPU (via OpenACC or CUDA Fortran) directly to TorchFort routines. Internally, data will be copied to the corresponding device if the model device differs from the device the array is allocated on; otherwise, TorchFort uses zero-copy semantics where possible to avoid duplicating data. In inference mode, the output data will be copied into the buffer provided by the user. 

\subsection{ENNUF}\label{subsec:packages:ennuf}
 
Easy Neural Networks for Use in Fortran (ENNUF) is a Python-based package that can be used to translate DL models pre-trained in Python to Fortran.

This package allows the user to train the DL model in Python, taking advantage of already existing and well-maintained libraries such as Tensorflow/Keras and PyTorch. After training their model in Python, the user can use ENNUF to create an ``ENNUF model'', an intermediate Python-based representation of an DL model which can then be translated to Fortran. This will return Fortran code which can then be added into the Fortran-based model of choice. The DL model will be saved as a new subroutine, 
allowing for inference in Fortran-based simulations, without requiring to call Python code, during runtime. 

Both PyTorch and Tensorflow/Keras are supported by ENNUF, or, alternatively, the user can also manually specify the network architecture.
ENNUF currently provides functionalities for implementing 1D neural networks, with available layers including dense layers, 1D convolutional layers, 1D pooling layers and several activation functions, among others. 

ENNUF is robust to changes in Fortran compilers and does not require I/O during deployment of the Fortran-based model to read the weights as they are already stored as compile time constants in the Fortran code. 

\subsubsection*{SimpleNet implementation}

As with FTorch and TorchFort, the ENNUF implementation of the SimpleNet included here is based on the reference implementation in PyTorch.
The difference with those packages is that this is not the only option - the model could also have been implemented in TensorFlow, for example.
We begin with the Python script shown in Listing \ref{lst:hello:ennuf_python}, which sets up the PyTorch SimpleNet model, converts it into ENNUF's intermediate representation, and then auto-generates a Fortran module containing the code required to run inference on the SimpleNet model.
Running this Python script from the command line will produce a file \texttt{ennuf\_simple\_net\_mod.f90} containing a Fortran module that implements inference in a subroutine called \texttt{placeholder}.
\begin{program}[t]
\begin{lstlisting}[language=Python, caption={Python program for generating the Fortran code for running inference on SimpleNet using ENNUF.}, label={lst:hello:ennuf_python}, numbers=none]
import numpy as np
from pathlib import Path

from pytorch_models.simplenet import SimpleNet
from ennuf.pytorch import from_sequential

# Set the path for the translated Fortran file
fortran_output_path = Path(__file__).parent.joinpath(
    "ennuf_simple_net_mod.f90"
)

# Get the SimpleNet model we want to translate
torch_model = SimpleNet()

# Create an ENNUF model from this
ennuf_model = from_sequential(
    torch_model,
    input_shape=(5,),
    input_layers_have_channels=False,
    dtype=np.float32,
)

# Create a Fortran module from this ENNUF model
ennuf_model.create_fortran_module(
    fortran_output_path, overwrite=True
)
\end{lstlisting}
\end{program}

Having generated the required Fortran code, we can import the \texttt{placeholder} subroutine for use in a Fortran program, as demonstrated in Listing \ref{lst:hello:ennuf}.
\begin{program}[t]
\begin{lstlisting}[language=Fortran, caption={Fortran program for running inference on SimpleNet using ENNUF.}, label={lst:hello:ennuf}, numbers=none]
program simplenet_ennuf
  use, intrinsic :: iso_fortran_env, only: sp => real32
  use placeholder_mod, only: placeholder
  implicit none
  
  ! Set working precision
  integer, parameter :: wp = sp
  
  ! Set up Fortran data structures
  integer, parameter :: N = 5 ! layer size
  real(kind=wp), dimension(1, N) :: in_data
  real(kind=wp), dimension(1, N) :: out_data

  ! Initialise arbitrary input data
  in_data(1,:) = [0.0_sp, 1.0_sp, 2.0_sp, 3.0_sp, 4.0_sp]

  ! Run inference
  call placeholder(in_data, out_data)
  write (*,*) "Model output:"
  write (*,*) out_data
end program simplenet_ennuf
\end{lstlisting}
\end{program}

\subsection{SmartSim}\label{subsec:packages:smartsim}
SmartSim development began in 2019 to increase AI/ML use in scientific simulations. 
Since inception, a client-server approach forms the core solution to calling neural networks from C, Fortran, and C++ simulations in an implementation-agnostic way (i.e., supporting ONNX, Tensorflow, and PyTorch).
To do this, SmartSim relies on a companion library SmartRedis, which provides lightweight communication clients that put/receive tensors and other data types into a Redis-backed database (which is capable of running inference). 
Notably, SmartSim was used to demonstrate the first use of a neural network parameterization inside a realistic, global ocean case \cite{SmartSim}.

Due to its ability to coordinate workflows, SmartSim has since primarily been leveraged to enable HPC-AI workflows which involve AI-in-the-loop and AI-around-the-loop motifs \cite{BrewerMotifs}.
Development of this project has largely shifted towards the open-source workflow runtime RHAPSODY \cite{RHAPSODY} and the in-memory data exchange library radex, co-developed by HPE and the RADICAL Lab at Rutgers University.
This paper focuses on SmartSim over RHAPSODY/radex due to former's relative maturity, however new adopters are encouraged to pursue the latter.

\subsubsection*{SimpleNet implementation}

Listing \ref{lst:hello:smartsim} contains a Fortran program, which makes use of a SmartSim client to run inference on the input Fortran array.
This involves three client calls: first set the input tensor in the database, second run the model, and third unpack the output tensor.
\begin{program}[t]
\begin{lstlisting}[language=Fortran, caption={Fortran program for running inference on SimpleNet using SmartSim.}, label={lst:hello:smartsim}, numbers=none]
program simplenet_smartsim
  use, intrinsic :: iso_fortran_env, only : sp => real32
  use smartredis_client, only : client_type
#include "enum_fortran.inc"
  implicit none

  ! Set working precision for reals
  integer, parameter :: wp = sp

  ! Set up Fortran data structures
  integer, parameter :: N = 5
  real(wp), dimension(N) :: in_data
  real(wp), dimension(N) :: out_data

  type(client_type) :: client
  character(len=32), parameter :: model_name = "simplenet"
  character(len=32), parameter :: input_key = "input"
  character(len=32), parameter :: output_key = "output"
  integer :: istat

  istat = client%initialize("simplenet_inference")
  if (.not. istat == SRNoError) then
    error stop "Error initializing SmartRedis client"
  endif

  ! Initialise arbitrary input data
  in_data = [0.0_wp, 1.0_wp, 2.0_wp, 3.0_wp, 4.0_wp]

  ! Run inference
  istat = client%put_tensor(input_key, in_data, [N])
  if (.not. (istat == SRNoError)) then
    error stop "Error setting input tensor"
  endif
  istat = client%run_model(model_name, [input_key], &
                           [output_key])
  if (.not. (istat == SRNoError)) then
    error stop "Error running model"
  endif
  istat = client%unpack_tensor(output_key, out_data, [N])
  if (.not. (istat == SRNoError)) then
    error stop "Error unpacking tensor"
  endif
  write (*,*) "Model output:"
  write (*,*) out_data(:)
end program simplenet_smartsim
\end{lstlisting}
\end{program}

SmartSim requires a Python-based driver program, which creates and manages the database and orchestrates data transfer between subprograms.
Such a driver program is provided in Listing \ref{lst:hello:smartsim_python}.
Again, we make use of the \texttt{model\_torchscript.pt} model file in TorchScript format.
Modifying the driver program to run on GPU can be achieved by replacing line 6 with \texttt{device = "gpu"}.
The inference database can also be deployed in three separate configurations that match the storage and workload requirements:
\begin{itemize}
    \item Single node: The database is hosted on a single node; the simplest deployment
    \item Clustered: The database is sharded over multiple nodes; allows for multiple simultaneous requests and large in-memory storage
    \item Co-located: A database is deployed on every compute node of the underlying simulation; ideal for low-latency, on-node only applications.
\end{itemize}
Running the Python script on the command line will run inference for the SimpleNet example, including the Fortran code in Listing \ref{lst:hello:smartsim}.
\begin{program}[t]
\begin{lstlisting}[language=Python, caption={Python program for driving the SimpleNet experiment using SmartSim.}, label={lst:hello:smartsim_python}, numbers=left]
import torch
from pytorch_models.simplenet import SimpleNet
from smartsim import Experiment

# Set up experiment
device = "cpu"
db_type = "standard"
exp = Experiment(
    f"simplenet-inference-smartsim-{db_type}-{device}",
    launcher="local"
)

# Create model for running inference in Fortran
sim_with_inference_rs = exp.create_run_settings(
    exe="fortran_sim_with_inference"
)
sim_with_inference = exp.create_model("sim_with_inference", sim_with_inference_rs)
sim_with_inference.add_ml_model(
    "simplenet",
    "TORCH",
    model_path="model_torchscript.pt",
    device=device,
)
exp.generate(sim_with_inference, overwrite=True)

# Create database and start experiment
if db_type == "standard":
    db = exp.create_database(port=6381, interface="lo")
    try:
        exp.start(db, sim_with_inference)
    finally:
        exp.stop(db)

elif db_type == "colocated":
    sim_with_inference.colocate_db_uds()
    exp.start(sim_with_inference)
\end{lstlisting}
\end{program}

While not shown here, another valid paradigm for online inference with SmartSim is to consider an inference script as its own separate workflow application (i.e., something similar to the above \texttt{sim\_with\_inference}) and use the database as an intermediary to exchange inputs/outputs.
This modality was used in the online training inference workflow in \cite{maricCombiningMachineLearning2024}.

In contrast to the other packages here, these examples cannot be captured in a single program or script.
This is by design as SmartSim/SmartRedis views DL as part of a larger-scale workflow instead of a single application. Workflows built with SmartSim tend to follow a service-oriented architecture with data being used to loosely couple workflow components.

\subsection{neural-fortran}\label{subsec:packages:nf}

neural-fortran is a pure Fortran library for DL that prioritizes ease of use and providing commonly used DL layer architectures.
It currently supports training and inference of arbitrarily deep fully-connected and convolutional neural networks.
Internally, neural-fortran models layers, optimizers, and activation functions using abstract derived types that are extended with concrete implementations (\textit{e.g.}, a 2D max pooling layer, an Adagrad optimizer, or a ReLU activation) that are exposed to the user.
On the application side, the user thus constructs a network by providing an arbitrarily long array of concrete layers.
This user-facing API is inspired by - and to an extent models - the Keras Sequential API \cite{chollet2021deep}.
Although neural-fortran does not use any vendor-specific acceleration paradigm such as OpenMP, OpenACC, or CUDA, it leverages \texttt{do concurrent} and whole-array arithmetic throughout the computational kernels to allow compiler-driven GPU builds once they become available.
It does, however, provide data parallelism using Fortran 2018 collective subroutines, which enables out-of-the-box distributed parallel computing with compilers that support it.
For accessibility to the broader Fortran ecosystem of libraries and applications, neural-fortran provides both CMake and Fortran Package Manager (fpm) \cite{kedward2022state,fpm} configuration files.

\subsubsection*{SimpleNet implementation}

In the case of neural-fortran, we are able to define the SimpleNet model and run inference in the same file, as demonstrated in Listing \ref{lst:hello:nf}.
Neural-fortran's user-facing module \verb|nf| exposes the derived type \verb|network|, the layer constructor functions \verb|dense| and \verb|input|, and the linear activation function \verb|linear|.
Not shown in this listing, \verb|nf| also exposes other types of neural network layers, activation and loss functions, optimizers (used for backpropagation during training), and evaluation metrics. The \verb|network| type constructor expects an array of layer functions as input, akin to Keras's traditional sequential API. The \verb|layer| type-bound subroutine \verb|set_params| gives direct access to the user (or the Fortran application leveraging neural-fortran) to set layer weights and biases; the same type-bound subroutine is available for the \verb|network| type. Although neural-fortran does not export data to other frameworks' model file formats, \verb|set_params| (and its read counterpart, \verb|get_params|) can be used to make arbitrary readers and writers of model parameters.

\begin{program}[t]
\begin{lstlisting}[language=Fortran, caption={Fortran program for defining and running inference on SimpleNet using neural-fortran.}, label={lst:hello:nf}, numbers=none]
program simplenet_nf
  use, intrinsic :: iso_fortran_env, only : sp => real32
  use nf, only: dense, input, linear, network
  implicit none

  ! Set working precision for reals
  integer, parameter :: wp = sp
  
  ! Set up Fortran data structures
  integer, parameter :: N = 5 ! layer size
  real(wp), dimension(N), target :: in_data
  real(wp), dimension(N), target :: out_data

  ! Set up neural-fortran data structures
  type(network) :: simplenet
  real :: w(N,N) = 0, b(N) = 0
  
  integer :: i

  ! Initialise arbitrary input data
  in_data = [0.0_wp, 1.0_wp, 2.0_wp, 3.0_wp, 4.0_wp]

  ! Specify pre-defined weights
  do i = 1, N
    w(i,i) = 2
  end do

  ! Set up neural-fortran model
  simplenet = network([ &
    input(N), dense(N, activation=linear()) &
  ])
  call simplenet%layers(2)%set_params([pack(w, .true.), b])

  ! Run inference
  out_data(:) = simplenet%predict(in_data)
  write (*,*) "Model output:"
  write (*,*) out_data(:)
end program simplenet_nf
\end{lstlisting}
\end{program}

\subsection{Fiats}\label{subsec:packages:fiats}  
Fiats has dual aims: (1) supporting research in training and deploying surrogate neural networks for computational science and (2) supporting the examination and advancement of Fortran's suitability for deep learning~\cite{fiats}.  To support the use of advanced language features, Fiats developers engage compiler developers in a sort of co-design,  influencing the design of Fiats and the compilers.

Fiats also facilitates users' adoption of advanced language features by, for example, publishing mostly \verb|pure| procedures, including some \verb|elemental| procedures. The former supports functional and parallel programming, whereas the latter supports array and parallel programming.  To wit, Fortran requires procedures invoked inside a \verb|do concurrent| construct to be \verb|pure|.  Compilers from the  five vendors automatically parallelize \verb|do concurrent| on CPUs or GPUs: NVIDIA, Intel, HPE, LLVM, and LFortran. LFortran, for example, optionally translates \verb|do concurrent| to CUDA, HIP, or Metal for NVIDIA, AMD, or Apple GPUs respectively, or to OpenMP for CPUs.

A study of an atmospheric aerosol surrogate model trained in PyTorch and exported to a JSON file by the Fiats companion package Nexport  showed that LLVM's automatic tarnslation of \verb|do concurrent| to OpenMP for CPUs achieves parallel efficiency comparable to  that achieved with explicit OpenMP directives in the source~\cite{rouson2025automatically}.  Supporting  \verb|do concurrent| thus offers a path toward performance portability.  

\subsubsection*{SimpleNet implementation}
As with neural-fortran, Fiats users exercise fine-grained control over the neural-network parameters.  The SimpleNet implementation in Listing~\ref{lst:hello:fiats} line 16 invokes a \verb|neural_network_t| constructor function with array arguments for the number of nodes per layer, the weights, the biases, and some metadata.  The metadata array is of type \verb|string_t| from the Julienne correctness-checking framework~\cite{rouson2025idiomatic}, a Fiats dependency.  A \verb|string_t| array emulates a variable-length character array.  Defining all layers at once enables Fiats to store the biases and weights in contiguous 2D and 3D arrays, respectively.  This choice facilitates unit-stride memory accesses across any adjacent layers with matching widths.  Such access patterns utilize caches very efficiently in uniform-width regions at the cost of requiring padding for non-uniform regions.

Listing~\ref{lst:hello:fiats} demonstrates the functional programming patterns and array programming features that are also used internally in Fiats. Each \verb|associate| statement defines immutable state.  Each function is \verb|pure|.  Expressions manipulate whole arrays. The \verb|infer| function in line 28 is \verb|elemental| so it accepts \verb|tensor_t| arguments  any rank and returns \verb|tensor_t| objects of the same rank as the argument -- a scalar \verb|in_data| in the listing or an array of up to rank 15.  Additional training and inference examples in the context of cloud microphysics and aerosols are in~\cite{rouson2025cloud}.

\begin{program}[t]
\begin{lstlisting}[language=Fortran, caption={Fortran program for defining and running inference on SimpleNe using neural-Fiats.}, label={lst:hello:fiats}, numbers=right]
program simplenet_fiats
  use iso_fortran_env, only : output_unit
  use julienne_m, only : string_t, csv
  use fiats_m, only : neural_network_t, tensor_t
  implicit none
                      ! nodes per layer:
  integer, parameter :: nodes(*) = [5, 5]
  integer, parameter :: m = maxval(nodes), n = size(nodes)
  integer i, j

  associate( & ! w: identity-matrix weights, b: zero biases
     w       => [([(merge(1., 0., i==j), i=1,m)], j=1,m)] &
    ,b       => [(0., i=1,m)]                             &
    ,in_data => tensor_t([0., 1., 2., 3., 4.])            &
  )
    associate( & ! construct neural network:
      simple_net => neural_network_t(    &
        nodes    = nodes                 &
       ,weights  = reshape(w, [m,m,n-1]) &
       ,biases   = reshape(b, [m,n-1])   &  ! network name:
       ,metadata = [                string_t("simplenet") &
                      ! author              | time stamp
             ,string_t("John Doe"), string_t("27Nov26")   &
                      ! activation function | not a resnet
             ,string_t("identity"), string_t("false")]    &
    ) )               ! perform inference:
      associate(out_data => simple_net%infer(in_data))
        write (output_unit, '(a)') "Model output:"
        write (output_unit, csv) out_data%values()
      end associate
    end associate
  end associate
end program simplenet_fiats
\end{lstlisting}
\end{program}


\section{Comparison}\label{sec:comparison}

In this section, we make a high-level comparison of the packages.
Table \ref{tab:comparison} summarises various characteristics of each package, including those related to the package library, its core functionality, high-performance computing (HPC) aspects, and interfacing to other frameworks.
Each category is discussed in detail in the following subsections.
\begin{table*}[ht]
    \centering
    \begin{tabular}{cc|cccccc}
        Category & Characteristic
        & FTorch    & TorchFort & ENNUF     & SmartSim  & neural-fortran& Fiats \\
        \hline
        \multirow{4}*{Library}
        & Open source
        & \cmark    & \cmark    & \cmark    & \cmark    & \cmark        & \cmark\\
        & License
        & MIT       & Apache 2.0& BSD-3     & BSD-2     & MIT           & BSD-3-LBNL\\
        & Build system
        & CMake     & CMake     & Pip/Conda & Pip       & fpm/CMake     & fpm\\
        & Languages
        & Fortran, C, \cpluspluslogo\ & Fortran, C, \cpluspluslogo\  & Python & Python & Fortran & Fortran\\
        \hline
        \multirow{4}*{Core}
        & Inference
        & \cmark    & \cmark    & \cmark    & \cmark    & \cmark        & \cmark\\
        & Online training
        & \cmark    & \cmark    & \xmark    & \cmark    & \cmark        & \cmark\\
        & Reinforcement learning
        & \xmark    & \cmark    & \xmark    & \cmark    & \xmark        & \xmark\\
        & Zero-copy
        & \cmark    & \cmark    & \cmark    & \xmark    & \cmark        & \cmark\\
        \hline
        \multirow{5}*{HPC}
        & Multi-worker support
        & \cmark    & \cmark    & \cmark    & \cmark    & \cmark        & \cmark\\
        & NVIDIA accelerator support
        & \cmark    & \cmark    & \xmark    & \cmark    & \cmark        & \cmark\\
        & Portable accelerator support
        & \cmark    & \xmark    & \xmark    & \cmark    & \cmark        & \cmark\\
        & Data residency: host
        & \cmark    & \cmark    & \cmark    & \cmark$^*$    & \cmark        & \cmark\\
        & Data residency: device
        & \xmark         & \cmark    & \xmark    & \xmark         & \xmark        & \xmark\\
        \hline
        \multirow{4}*{Interfacing}
        & PyTorch
        & \cmark    & \cmark    & \cmark    & \cmark    & \xmark        & \cmark\\
        & TensorFlow
        & \xmark    & \xmark    & \cmark    & \cmark    & \xmark        & \xmark\\
        & ONNX
        & \xmark    & \xmark    & \xmark    & \cmark    & \xmark        & \xmark\\
        & Keras
        & \xmark    & \xmark    & \cmark    & \cmark    & \cmark        & \xmark\\
    \end{tabular}
    \caption{
        Table comparing characteristics of the six packages.
        The characteristics are grouped into those related to the library, its core functionality, high performance computing (HPC) aspects, and interfacing to other frameworks.
        \cmark$^*$: Note for SmartSim, the data resides in host memory of the database. 
    }
    \label{tab:comparison}
\end{table*}

\subsection{Library}\label{subsec:comparison:library}

The `Library' category of the table captures a high-level view of each package's core codebase.

The `Open source' and `License' characteristics show that all of the packages included in the comparison are open source, although the type of open source license they use varies.
Further, all packages are open to contributions.

`Build system' refers to the supported methods for installing the package, for which some packages come with multiple options.
`Languages' refers to the programming languages used in the core library (not including additional utilities, examples, or tests).
By examining the `Build system' and `Languages' characteristics, it becomes apparent that the infrastructure underlying the packages falls into three categories, from which we can group the packages into three pairs.
neural-fortran and Fiats are \emph{pure Fortran} packages that may be straightforwardly built using fpm.
The \emph{Torch-based} packages, FTorch and TorchFort, are also used from Fortran, but include C and \cpluspluslogo\ code, which makes the more general CMake build system more appropriate.
ENNUF and SmartSim are both driven from Python and are hence termed \emph{Python-driven}.
These are installable via the standard Pip and/or Conda Python build systems.

\subsection{Core functionality}\label{subsec:comparison:core}

The `Functionality' category of the table captures the core functionality available in each package.

As might be hoped, the `Inference' characteristic indicates that all packages in the study can load a pre-trained model into a Fortran program and run inference on it.
We refer to such a workflow as `offline training'.
That is, the model weights are fixed in the Fortran program that is running inference.
For the pure Fortran packages, the model will have been trained in Fortran.
For the Python-driven packages, the model will have been trained in Python.
Both Torch-based packages support training in either Python (via PyTorch) or in Fortran.

The term `online training' is somewhat overloaded in the DL literature.
However, we use the broadest definition here: that not all of the model weights are fixed when deploying the model in Fortran.
This allows us to train model (previously untrained or pre-trained) in Fortran, which typically involves computing a loss function, running the back-propagation operator, and taking optimisation steps.
As such, conducting online training requires these concepts to be exposed.
For the Torch-based packages, this is achieved by appropriate interfaces, while SmartSim can perform online training on the PyTorch (or other DL framework) constructs directly.
A key difference between how training is implemented in the Torch-based packages is the user interface.
TorchFort provides a prescribed training routine, which does not support customisation or retraining.
FTorch, on the other hand, is more flexible - allowing full customisation - but requires the user to write the training loop themselves.
To support this, FTorch provides worked examples for working with automatic differentiation, optimizers, and model training.
The pure Fortran packages implement loss functions, back-propagation, and optimisation in their core libraries.
The concept of online training is inconsistent with the design of ENNUF because it encodes model weights during code-generation and there is no way to modify these afterwards.

Reinforcement learning (RL) is not available in the core PyTorch library.
Separate projects implement reinforcement learning in PyTorch, for example Stable Baselines~\cite{stablebaselines2018}, Spinning Up~\cite{spinningup2018}, and PyTorch RL~\cite{PyTorchRL}. 
TorchFort implements most common RL algorithms in its \cpluspluslogo\ backend, using Stable Baselines as reference.
FTorch or ENNUF do not have similar interfaces. 
The aforementioned frameworks can also be used via SmartSim because it can use Python packages directly.

The `Zero-copy' characteristic refers to whether data copying is required between science model code and DL model code or if the framework supports operating directly on user's Fortran allocated data.
SmartSim is not able to achieve this because all data must be transferred through the database.
The other packages are able to achieve this on CPU only. TorchFort supports this functionality for CPU and GPU.

\subsection{HPC support}\label{subsec:comparison:hpc}

The `HPC' category of the table captures what parallelism approaches are possible with each package.

`Multi-worker support' refers to distributed computation such as the popular Message Passing Interface (MPI) approach.
This flavour of parallelism is sufficiently common in scientific computing that it is supported by all packages as a hard requirement for usability.

`Accelerator technology' is an umbrella term used to refer to hardware solutions that seek to perform specific computational kernels faster than would be possible on a traditional Computational Processing Unit (CPU).
Graphical Processing Units (GPUs) are notable examples of accelerator technologies, which are increasingly used in modern scientific workflows.
ENNUF does not currently support offloading to accelerators, but the other packages all have some level of accelerator support.
The Torch-based packages can build on the many accelerator backends provided by PyTorch.
TorchFort has been primarily developed at NVIDIA and therefore has excellent support for deploying and training Torch models on NVIDIA hardware.
FTorch supports AMD, Intel, and Apple Silicon GPUs in addition to the NVIDIA hardware that TorchFort is geared towards, making FTorch portable across popular accelerators.
SmartSim supports multiple accelerators in two ways. For inferencing within the Redis database itself, RedisAI interfaces with the C++ frontends for Torch, Tensorflow, and ONNX which themselves may be compiled against each accelerator's routines. Otherwise, for Python-based training or inferencing workflows, accelerator support is achieved by simply installing the correct variant of the package.
Acceleration can be achieved in neural-fortran by making use of the OpenCoarrays optional dependency, although this is currently limited to the GNU Fortran compiler.
Fiats takes a different approach, centering around exposing loop-level parallelism via the \texttt{do concurrent} construct and Single-Program, Multiple Data (SMPD) parallelism via `multi-image' (e.g., multithreaded or multiprocess) execution.
This approach comes with the great advantage of achieving acceleration in Fortran \emph{without any dependencies}.
However, it does require a compiler that implements the appropriate parts of the Fortran 2023 standard, which currently limits options somewhat.
For pure Fortran packages, the compiler is the performance portability layer, so the support for different accelerator types is dependent on the user's choice of compiler.
For example, users can make use of Apple Silicon GPUs if they compile Fiats with the LFortran compiler \cite{LFortran}.

In the context of accelerator technologies, there is a split between the `host' device (typically a CPU) and the target accelerator device.
One of the limitations of using accelerator technology is the data transfer between host and device, which is typically slow compared with computation on the device.
This can be mitigated through hardware solutions - for example unified memory architectures such as NVIDIA's Grace Hopper superchip.
Alternatively, an effective software solution can be to keep data on the accelerator device for as much of the program as possible.
`Data residency' speaks to this approach.
As may be expected, all packages support data residing on the host - typically a CPU.
A subset of the packages support data residing on the target device. TorchFort in particular supports user data residing in GPU memory, with native Fortran GPU allocations provided via CUDA Fortran or OpenACC/OpenMP runtimes. This enables TorchFort to interoperate well with pre-existing GPU-accelerated Fortran software.
While it would be possible to set this up for NVIDIA hardware in FTorch, too, the approach is not straighforwardly generalisable to other GPU types and so is not currently available.

\subsection{Interfacing}\label{subsec:comparison:interfacing}

Finally, the `Interfacing' category details which of the major DL frameworks each package supports interfacing with.
While all packages can load a pre-trained model, the model formats that they support vary.

The Torch-based packages are inherently tied to PyTorch and therefore are incompatible with TensorFlow.
PyTorch does provide an option to use ONNX, but this has not been exposed in FTorch or TorchFort.
It is worth noting that the ONNX format is designed for inference and so cannot be used for online training.

Thanks to its generality, SmartSim can interface with PyTorch, TensorFlow, ONNX, Keras, or any other Python-based DL package.
ENNUF is also fairly general and supports models defined in both the PyTorch and TensorFlow frameworks, although it does not currently support the ONNX format.

As pure Fortran packages, neural-fortran and Fiats do not support direct interfacing with Python-based DL frameworks.
However, Fiats can be interfaced with PyTorch via the Nexport package \cite{Nexport}, while neural-fortran can be interfaced with Keras via its \texttt{nf-keras-hdf5} add-on.
Nexport is a utility that converts between PyTorch model files and Fiats' JSON model format.
Since this can be done in either direction, Fiats can be used to train a PyTorch model as well as run inference.
Nexport could be extended to support TensorFlow model files but this is currently slated as future work.

\subsection{Further discussion}\label{subsec:comparison:further}

This subsection discusses topics that are too nuanced to be captured using simple \cmark\, or \xmark\, symbols in Table \ref{tab:comparison}.  The first topic is \emph{reproducibility}: the extent to which the package reproduces results.
This is relevant for packages that interface with Python-based DL frameworks because the user may want to train their DL model `offline' in Python and then deploy it `online' in Fortran.
They expect to obtain the same results regardless of whether the DL model is deployed in Python or Fortran.
If you have a DL implementation in PyTorch (say) then it is good practice to verify that you obtain the expected results in your Fortran DL solution before deploying it.

\emph{Performance portability} is another topic HPC-relevant topic, although it is harder to assess than the characteristics elaborated in Subsection \ref{subsec:comparison:hpc}.
Regarding ENNUF, the library outputs standard Fortran code with no architecture-specific runtime dependencies, making the generated code highly portable. Any performance portability is largely delegated to existing Fortran compilers and their ability to optimise for the target platform.  
For pure Fortran implementations, the compiler is the performance portability layer.
As such, a user seeking to achieve high performance on a given architecture should try compiling Fiats or neural-fortran with a Fortran compiler that is known to be well-suited to that architecture.



%
%
%
%


\section{Recommendations}\label{sec:recommendations}

This section presents common use cases and recommends packages that  provide the best solutions.
Much of this information can be deduced from Table \ref{tab:comparison}, based on the functionality the user seeks use (`Core' row group), the hardware platform (`HPC' row group), and any DL backends they will use (`Interfacing' row group).
However, we hope that a situational, qualitative analysis is informative for readers.

\begin{figure}[t]
    \centering
    \subfloat[Academic]{\includegraphics[width=0.2\textwidth]{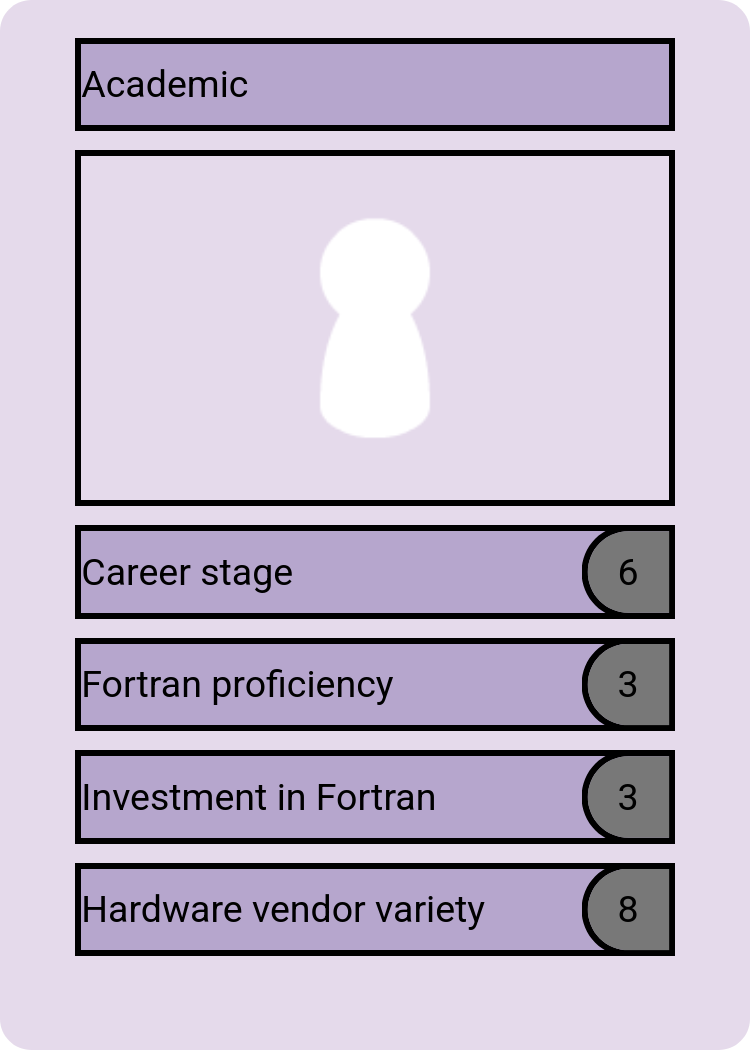}}
    \:
    \subfloat[Research Software Engineer]{\includegraphics[width=0.2\textwidth]{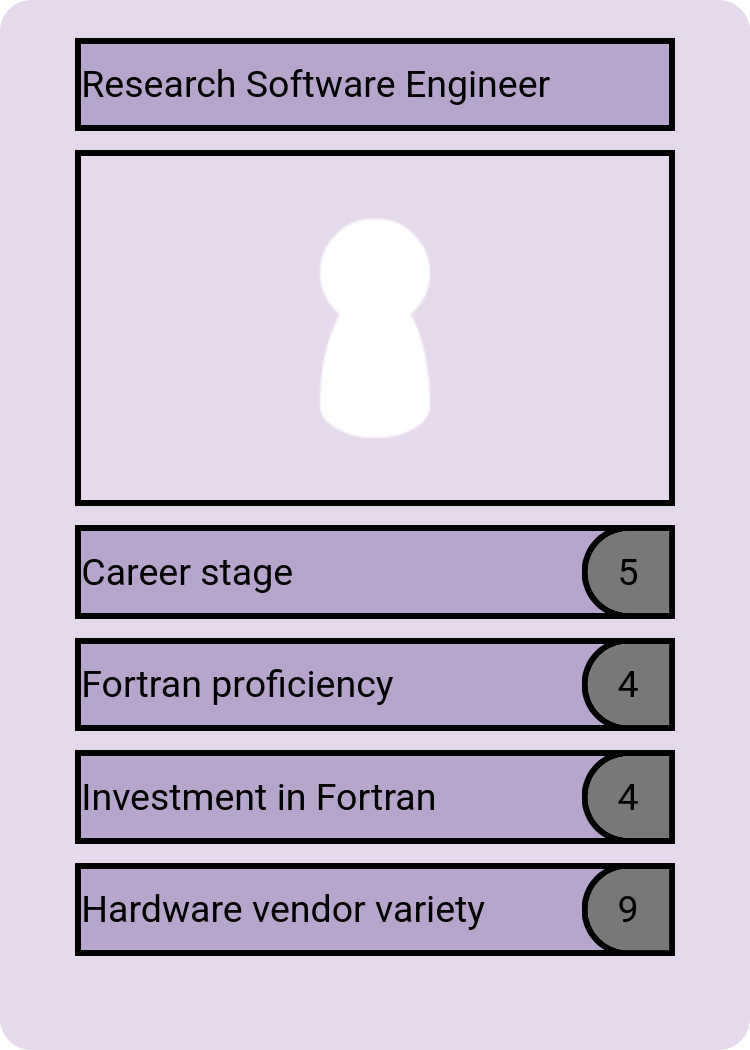}}
    \\
    \subfloat[Simulation Architect]{\includegraphics[width=0.2\textwidth]{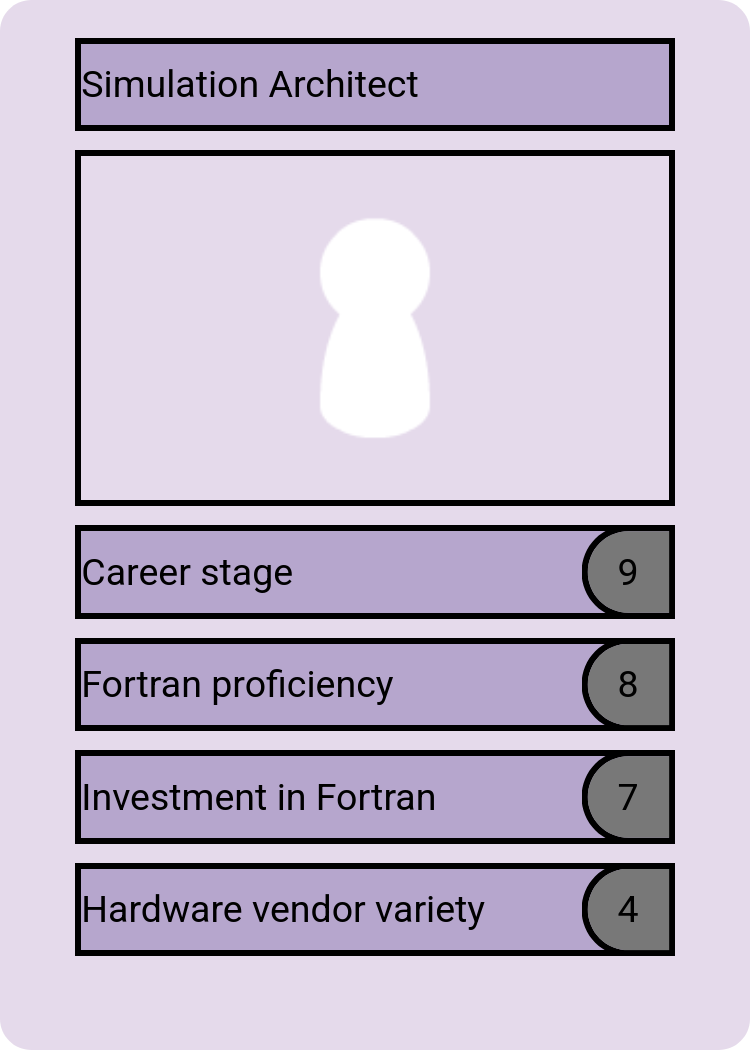}}
    \:
    \subfloat[Data scientist]{\includegraphics[width=0.2\textwidth]{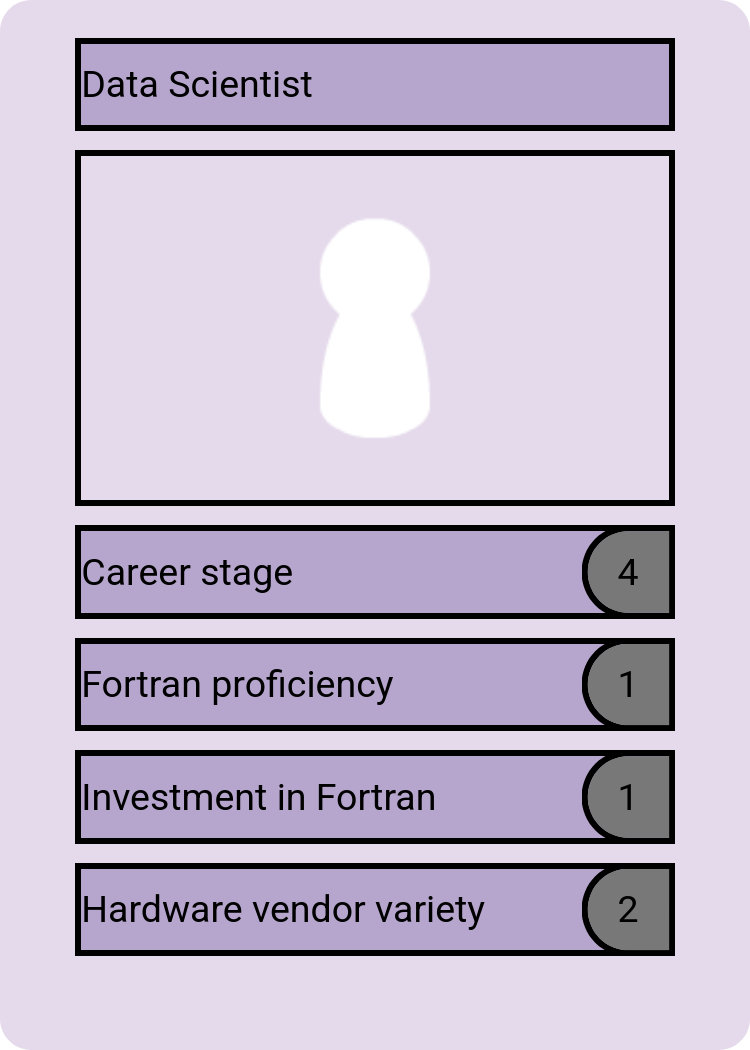}}
    \\
    \subfloat[Environmental scientist]{\includegraphics[width=0.2\textwidth]{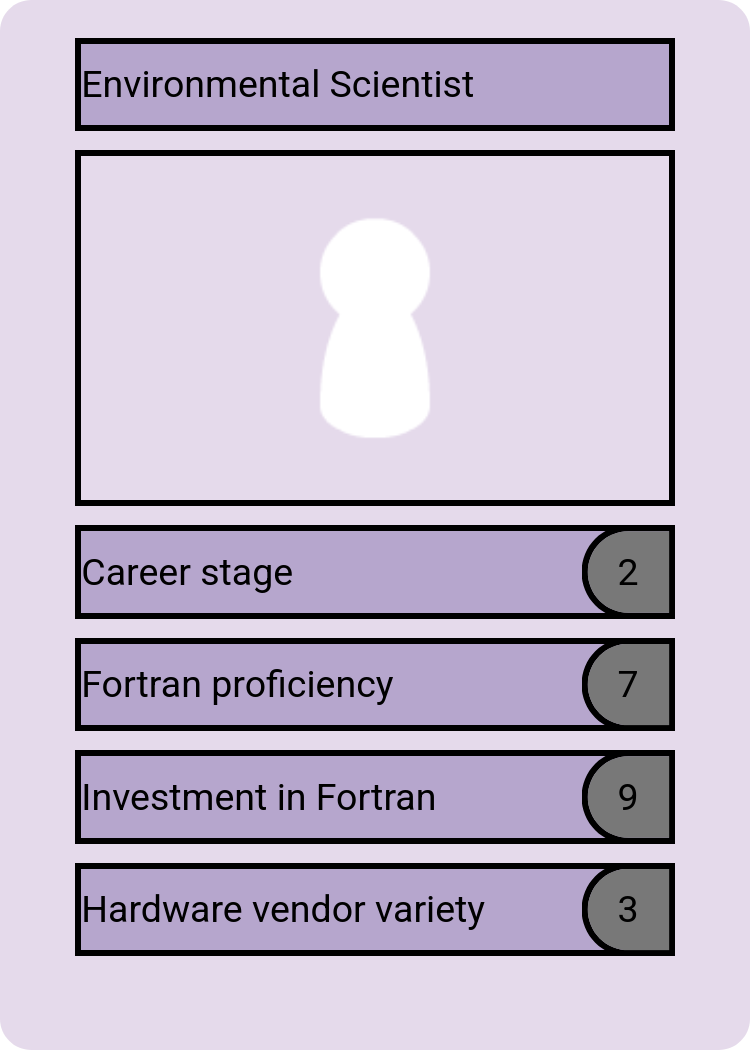}}
    \:
    \subfloat[Fortran enthusiast]{\includegraphics[width=0.2\textwidth]{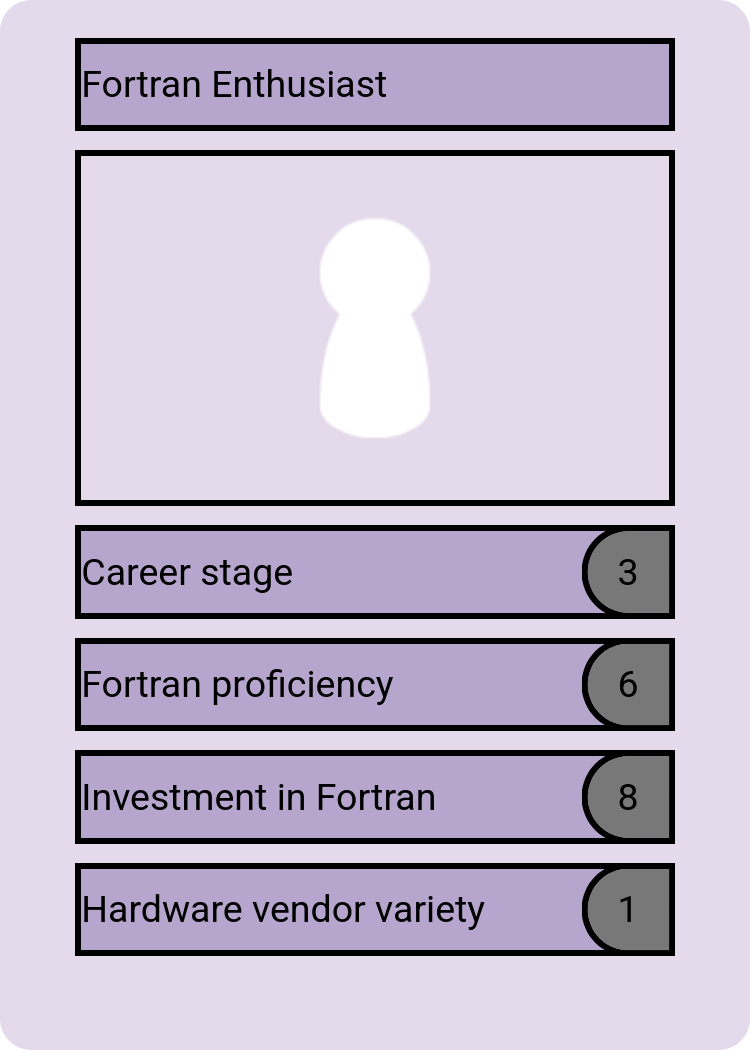}}
    \caption{
        Cards representing proficiencies and proclivities of the different personas.
        Pawn icon courtesy of \cite{Kenney}.
    }
    \label{fig:recommendations:personas}
\end{figure}

We build on the information available in the table by building up a set of `personas'.
We hope these will guide the reader towards a suitable package.
Figure~\ref{fig:recommendations:personas} depicts a card for each persona, including each persona's characteristics, proficiencies, and proclivities as represented by integer values in the reange one to nine.
We discuss the individual personas in the following subsections.

For the `Career stage' characteristic, 1 indicates students or junior members of staff and 9 indicates the most senior members of staff such as CEOs.
Fortran proficiency refers to the persona's knowledge and experience with Fortran  software development.
The `Investment in Fortran' proclivity refers to how invested the persona is in the Fortran ecosystem and community.
A low value indicates that the persona would be happy (or even prefer) to switch to a different programming language, whereas a high value indicates strong support for Fortran and/or being responsible for a large volume of Fortran code.
The `Hardware vendor variety' characteristic relates to the heterogeneity of the types of hardware available to the persona in terms of different vendors.
That is, a low value for this characteristic indicates that the persona only uses hardware designed and made by a small number of vendors, whereas a high value indicates that the persona has access to hardware designed and made by a wide variety of vendors.

The presented persona collection is not exhaustive; each is a snapshot of an identity with which the reader might identify.
For example, the reader might have the job title of one persona but a career stage matching another one.
The space of all possible combinations is much larger, but
some traits of each persona are common while other traits might conflict across personas.
For example, the Fortran Enthusiast  would be unlikely to have a low level of investment in Fortran while the Simulation Architect would be unlikely to be early-career.

\subsection{Academic}\label{subsec:recommendations:academic}

The academic persona is an established researcher who has access to several clusters with accelerators made by several vendors and who needs to run code on any of these platforms.
They are not necessarily a software expert so would prefer to avoid overly complex implementation details.
They don't have time to reimplement their code for each accelerator model and want to make use of a DL solution that they can easily set up on any system.
They are working with a Fortran-based model but  would be happy to switch to a model written in a different language in future projects.

Key values for this persona are ease-of-use and portability.
As such, FTorch is one clear choice because it supports all of the popular accelerators and has extensive documentation on how to set it up in a range of scenarios.
To date, most FTorch users have been academic researchers.
Further, if a later project is in C or C++, a similar approach could be taken, swapping out calls to FTorch subroutines for \texttt{libtorch} function calls.
The pure Fortran packages neural-fortran and Fiats may be inappropriate for this persona, given the persona's low Fortran proficiency; however, other academics familiar with Fortran might prefer these packages.
For this persona, we would not recommend SmartSim because of its steep learning curve.
TorchFort and ENNUF would not be appropriate because the former is not portable to non-NVIDIA acclerators and the latter is not accelerator-ready.

\subsection{Research Software Engineer}\label{subsec:recommendations:rse}

The research software engineer (RSE) persona works in a team with a strong track record of developing performant scientific software.
Like the academic persona, they work for a university and have access to a wide range of accelerators.
They work or have worked on several projects, including some Fortran projects.
The RSE's current project focuses on integrating DL into a large Fortran code.  Their key interest is achieving performance portability on the clusters they use.

Given the key value of performance portability, SmartSim and Fiats stand out to recommend.
With SmartSim, the RSE could fully customise the workflow  to optimise performance across hardware choices and with different parallelism approaches.
By contrast, Fiats places parallelization in the compiler's hand.
Achieving the best performance might require experimenting with several compilers.
Whereas the Flang and LFortran compilers use the GASNet networking middleware to support distributed-memory parallelism, for example, GFortran uses the Message Passing Interface (MPI).  Whereas Flang supports \verb|do concurrent| with OpenMP, LFortran offers OpenMP, NVIDIA's CUDA, AMD's HIP, or Apple's Metal.
Which combination performs best depends on the application, the hardware, and the underlying parallel programming model.
FTorch could also be appropriate; it inherits PyTorch's performance portability.
neural-fortran could also be appropriate.
We would not recommend TorchFort or ENNUF, however, for the same reasons as for the academic persona.

\subsection{Simulation Architect}\label{subsec:recommendations:architect}

The simulation architect persona is the arbiter of a Fortran code, i.e., the main `code owner'.
They lead a developer team and are sufficiently senior that they have the final say on most design decisions related to their code.
The code they own is primarily Fortran and is sufficiently large  that they would not prefer to stick with Fortran.
The architect's current project emulates certain sub-components of the code using DL.

Key values for this persona are robustness and reliability.
They want to set something up that works and they rely on it working for many years, with minimal maintenance. 

Instead of one recommendation, the architect must consider many tradeoffs.
Is this simulation code for general use and intended to enable a many users to experiment with different solutions?
If so, it may behoove the architect to design a generic interface for interfacing such as in \cite{Eophis}, treating the problem more like a coupling and/or IO problem.
Alternatively, if it's a production code, the architect might value robustness and reliability most. 

\subsection{Data scientist}\label{subsec:recommendations:data}

The data scientist persona is not a Fortran expert and mainly works with established DL tools in Python.
Their current project supports Fortran developers, but their next project will likely be something else entirely.
Their lab invests heavily in hardware from a small number of vendors. 
They use one cluster for all development.

Key values for this persona are the ability to customise DL model architectures and to interface with Python-based DL frameworks.
We recommend the data scientist to use TorchFort in the first instance, as it is the best equipped for straightforwardly using the broad range of available PyTorch architectures, including RL.
TorchFort would be a particularly good fit if the persona's lab uses NVIDIA hardware.
As someone used to working in Python and seeking full customisation of DL code, SmartSim could also be a good fit.
FTorch could work well for this persona, provided RL is not required.
For this persona, we would not recommend ENNUF because it is not sufficiently fully featured.
We would not recommend the pure Fortran packages because they are too embedded in Fortran for this persona's requirements.

\subsection{Environmental scientist}\label{subsec:recommendations:environmental}


The environmental scientist persona works in a  domain that uses Fortran extensively for model code and Python for post-processing code.
They work with both languages and have been tasked with developing an interface for their colleagues' PyTorch or TensorFlow models for DL-based parametrisations.
They don't have an interest in or need to train DL models.
The scientist is early-stage but already has a good amount of experience with Fortran.

A key value for this persona is a clear separation-of-concerns, allowing them to work on Python and Fortran implementations independently and not need to think too much about the interfacing.
We would recommend the environmental scientist persona to use ENNUF in the first instance.
Among the non-pure-Fortran packages, it is the one with the clearest separation-of-concerns.
Further, while ENNUF may be used more widely, it designed with environmental sciences  in mind and so would likely be a good fit for the persona's use case.
Given that the persona has high Fortran proficiency, they could alternatively use Fiats, making use of the Nexport utility to convert PyTorch models into a Fortran-readable format.
Like ENNUF, SmartSim also has a separation-of-concerns, although interface code is required.
If the scientist is willing to write such interfaces then it could be a good fit for their needs.
FTorch, TorchFort, and neural-fortran could all also work well for this persona.
Indeed, the majority of FTorch's use cases thus far have been conducted by researchers working in the geoscience domain.
For this particular persona, we would not recommend neural-fortran, unless the environmental scientists uses Keras to define their DL models.

In domain-specific cases, it would also be worth considering packages mentioned in the introduction \cite{ATHENA,PUMAS,TorchClim,Eophis,FV3GFS}.

\subsection{Fortran enthusiast}\label{subsec:recommendations:fortran}

The Fortran enthusiast persona wants to embrace Fortran's approach to HPC and to support Fortran by using the community tooling available wherever possible.
This persona is a hobbyist who works on personal projects that don't need to run on high-performance computers in their spare time.
While they care about efficiency, their laptop is sufficient for the kind of code they typically run.
The Fortran enthusiast mainly likes to investigate Fortran in side-projects to their regular work.

Key values for this persona are open-source software and Fortran-based tooling.
Clearly, we would recommend a reader identifying with this persona to use neural-fortran or Fiats, both of which give rise to performance portability through the \texttt{do concurrent} construct \cite{caplan2024portability}.
Their key differences lay in feature offering, API style, and development priorities. Neural-fortran supports a wider range of layer types (and thus, network architectures) while emphasizing API simplicity and ease of use, inspired by Keras's sequential API. Fiats, has a more bespoke API and puts stronger emphasis on  functional programming patterns with most of the API comprising \verb|pure| functions, satisfying a language requirement for invocation inside \verb|do concurrent| constructs. This facilitates automatic offloading of computation to accelerators, which five compiler vendors offer (NVIDIA, HPE, Intel, and Flang, LFortran) and a sixth compiler will offer in its next major-version release (GCC 17). While neural-fortran provides offers convolutional networks, Fiats offers residual networks.  These offerings reflect the needs of user applications that have leveraged these frameworks.
Both packages build with \verb|fpm|~\cite{fpm}.
Neural-fortran also builds with CMake.


\section{Conclusion}\label{sec:conclusion}

In this review paper, we make a detailed comparison of six prominent packages that bring deep learning (DL) technology to the Fortran programming language.
As may be expected, there are no neat conclusions in terms of one package being better than the rest.
However, we endeavour to guide the reader towards the best suited package for their use case through a combination of qualitative descriptions and comparisons, code snippets, a table of characteristics and features, and a set of `personas' and associated recommendations.

Let us touch on the six packages with brief statements of their strengths and weaknesses.
The SmartSim Python-based coupling package shows many promising characteristics, including full control and customisability, but its steep (human) learning curve means that it is better suited to advanced users, especially those building complex HPC-AI workflows.
On the other hand, ENNUF -- the other Python-based package we consider -- is well suited for beginners to quickly get something working that they can easily understand, thanks to its clear separation of concerns, but does not currently support advanced architectures or online training.
FTorch and TorchFort build on the popular PyTorch framework and therefore inherit any advancements its developers make, although this does mean that API changes and feature deprecation can be problematic.
TorchFort is more fully featured, with support for reinforcement learning, while FTorch supports a wider variety of accelerator hardware and focuses more on ease-of-use.
Finally, the pure Fortran packages neural-fortran and Fiats come with minimal dependencies and are independent of DL frameworks but as a result may not implement all of the most recent features.


\section*{Acknowledgments}
FTorch is primarily developed at ICCS and has received support from Schmidt Sciences, LLC. and Accelerate-C2D3.
Development of neural-fortran was partly supported by NASA Goddard Space Flight Center and by Wageningen University and Research.
Fiats is developed primarily at Lawrence Berkeley National Laboratory on projects supported by the U.S. Department of Energy, Office of Science, Office of Advanced Scientific Computing Research.

\bibliographystyle{IEEEtran}
\bibliography{bibliography.bib}

\vfill

\end{document}